%% file: main.tex
\documentclass[10pt,twocolumn,letterpaper]{article}
\ifdefined\pdfsuppressptexinfo\pdfsuppressptexinfo=15\relax\fi
\ifdefined\pdfinfoomitdate\pdfinfoomitdate=1\relax\fi
\ifdefined\pdftrailerid\pdftrailerid{}\fi
\usepackage[pagenumbers]{cvpr}
\input{preamble}
\definecolor{cvprblue}{rgb}{0.21,0.49,0.74}
\usepackage[pagebackref,breaklinks,colorlinks,allcolors=cvprblue]{hyperref}
\title{AuxGeoWAM: Auxiliary Geometry Denoising for World Action Models}
\author{ZhiYuan Feng\textsuperscript{1}\thanks{\,Work done during an internship at Microsoft~Research~Asia.}\quad Zhenhua Liu\textsuperscript{2}\quad Yu Deng\textsuperscript{2}\quad Jianfeng Xiang\textsuperscript{1}\quad Sicheng Xu\textsuperscript{2}\quad Qixiu Li\textsuperscript{1}\\[3pt]
        Sen Ye\textsuperscript{3}\quad Chengbo Yuan\textsuperscript{1}\quad Zelong Lv\textsuperscript{2}\quad Lin Luo\textsuperscript{2}\quad Jiaolong Yang\textsuperscript{2}\thanks{\,Corresponding author.}\quad Baining Guo\textsuperscript{2}\\[5pt]
        \normalsize\textsuperscript{1}Tsinghua University\qquad \textsuperscript{2}Microsoft Research Asia\qquad \textsuperscript{3}Peking University}
\hypersetup{
  pdftitle={\thetitle},
  pdfauthor={ZhiYuan Feng, Zhenhua Liu, Yu Deng, Jianfeng Xiang, Sicheng Xu, Qixiu Li, Sen Ye, Chengbo Yuan, Zelong Lv, Lin Luo, Jiaolong Yang, Baining Guo},
  bookmarksnumbered=true,linktoc=all
}

\renewcommand{\cvprsect}[1]{\cvprsection[#1]{\texorpdfstring{\hskip -1em.~}{}#1}}
\renewcommand{\cvprsubsect}[1]{\cvprsubsection[#1]{\texorpdfstring{\hskip -1em.~}{}#1}}

\makeatletter
\apptocmd{\@maketitle}{%
  \noindent\makebox[\textwidth]{\begin{minipage}{.99\textwidth}
    \input{sec/0_abstract}
  \end{minipage}}\par
}{}{\PackageError{arxiv}{Could not attach the abstract to the title}{}}
\makeatother

\begin{document}
\maketitle
\addtocontents{toc}{\protect\setcounter{tocdepth}{-2}}
\input{sec/1_intro}
\input{sec/3_method}
\input{sec/4_experiments}
\input{sec/2_related_work}
\input{sec/5_conclusion}
\clearpage
{\small
  \bibliographystyle{ieeenat_fullname}
  \bibliography{main}
}
\input{sec/X_suppl}
\end{document}

%% file: preamble.tex
\usepackage{flushend}
\usepackage{colortbl,tabularx}
\usepackage{currfile}
\usepackage{caption}

\makeatletter
\newcommand{\experimentparagraph}{%
  \@startsection{paragraph}{4}{\z@}%
    {1.5ex \@plus .2ex \@minus .2ex}{-1em}%
    {\normalfont\normalsize\bfseries}}
\makeatother

%% file: sec/0_abstract.tex
\begin{abstract}
World action models (WAMs) learn robotic manipulation through joint visual prediction and action generation.
Yet reconstructing scene appearance does not explicitly constrain the relative 3D positions of the gripper, the object, and the placement target.
A depth error of just a few centimeters can lead to a missed grasp or a misplaced object.
Geometry can provide complementary supervision, but studying it through estimated targets can conflate the effect of supervision with reconstruction errors.
We build on high-quality geometric supervision to study its contribution to policy learning while limiting the influence of estimation errors.
In simulation, we construct these targets from ground-truth depth.
Our method, \textbf{AuxGeoWAM}, adds an auxiliary geometry diffusion transformer that denoises current and future XYZ point maps conditioned on the backbone's visual features.
Fixed asymmetric attention allows geometry to read visual features but prevents the policy from reading geometry tokens throughout training.
Geometric gradients thereby supervise the backbone without creating a forward dependency on the auxiliary branch.
Removing the branch at inference preserves the original inputs and inference architecture, avoiding additional requirements for accurate geometric observations at deployment.
AuxGeoWAM achieves \textbf{99.25\%} success on LIBERO and \textbf{93.17\%} on RoboTwin~2.0.
On LIBERO-Plus, the LIBERO-trained policy outperforms Fast-WAM-Joint by 6.35 percentage points without adaptation.
With Clean-only training on RoboTwin, the gains over the same baseline are 6.80 points on Random and 6.46 on Clean.
Across four real-world pick-and-place tasks, AuxGeoWAM achieves \textbf{75.0\%} success, 22.5 percentage points above the strongest evaluated baseline.
Ablations compare ground-truth XYZ and teacher features under head-only and three-view supervision.
\end{abstract}

%% file: sec/1_intro.tex
\section{Introduction}
\label{sec:intro}

\begin{figure}[!t]
    \centering
    \includegraphics[width=\columnwidth,height=0.36\textheight,keepaspectratio]{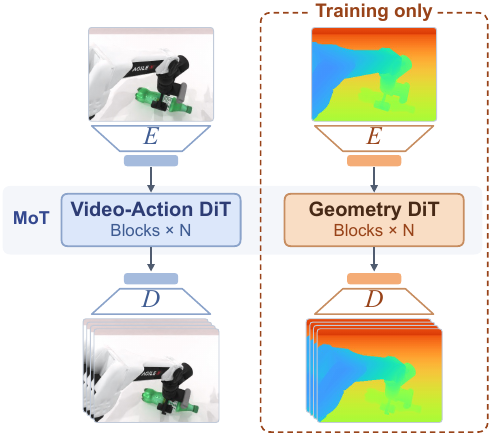}
    \caption{\textbf{AuxGeoWAM recipe.}
    The geometry branch (dashed box) denoises XYZ point maps during training and is removed at inference.}
    \label{fig:recipe}
\end{figure}

World action models (WAMs) learn from both demonstrated actions and the future observations that follow them~\cite{shen2026videovla,li2026causal,ye2026world,yuan2026fast}.
Predicting these observations encourages the model to capture how a scene responds to the robot, but predicting an interaction's appearance is not the same as learning its spatial structure~\cite{li2026wam4d,zhang2026learning}.
Visual prediction rewards accurate reconstruction of the entire scene, whereas grasping and placement depend on specific spatial relationships among the gripper, the object, and its destination.
We therefore use the 3D coordinates of scene points as an auxiliary training target for the visual features that a WAM uses to \mbox{generate actions}.
\looseness=1 %

Recent work has explored several ways to incorporate geometric supervision into WAM training. Some methods predict future scene geometry from visual features~\cite{ma2026geosem,li2026wam4d}; others transfer motion cues or spatial and temporal relations from pretrained teachers~\cite{yang20264d,zhang2026learning,xu2026relational}.
Even when the target is depth, its source varies: GaussianWAM~\cite{zhang2026gaussianwam} renders depth from a 3D Gaussian field built from teacher estimates, whereas MVG-WAM~\cite{chen2026mvgwam} records simulator depth to give its multi-view representations a metric scale.
A learned teacher can supply targets from RGB demonstrations alone, but a small gain in policy success does not tell us whether geometry offers little benefit or whether errors in those targets obscure its value.
Even after per-frame scale alignment, VGGT-$\Omega$~\cite{wang2026vggt} has mean absolute wrist-depth errors of 4.63--6.45\,cm and absolute relative errors of 17.65--21.50\% across the two wrist cameras and both splits (\cref{tab:teacher_depth_summary}).
We therefore use simulator ground-truth depth to construct XYZ targets and study what geometric supervision can contribute without this source of estimation error.

These XYZ targets can be constructed offline from recorded demonstrations.
A policy that takes geometry as input~\cite{shridhar2023perceiver,ke20243d}, by contrast, needs a reliable estimate of the current scene at decision time.
Depth measurements can be noisy or incomplete~\cite{an2024rgbmanip,chatterjee2015noise}, while reconstructing geometry from RGB adds computation to the control loop.
We therefore use geometry as a training target rather than a deployment input: it supervises the visual features used for action generation, but the robot can act without measuring depth or reconstructing \mbox{the scene in 3D}.
\looseness=1 %

\begin{figure*}[t]
    \centering
    \includegraphics[width=\textwidth]{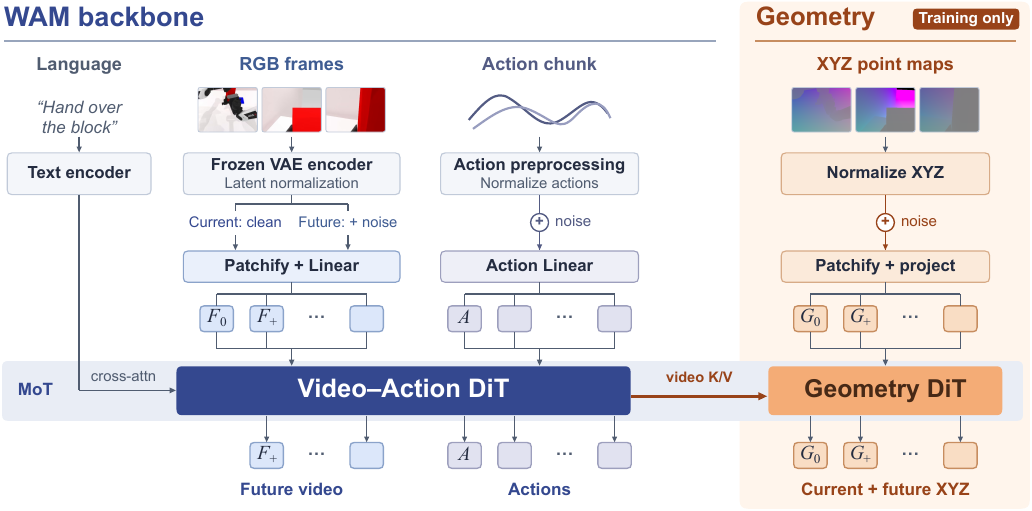}
    \caption{\textbf{AuxGeoWAM training architecture.}
    The training-only Geometry DiT (orange) reads keys and values from the video stream to denoise XYZ point maps; the video--action backbone does not read geometry tokens (\cref{fig:attention_masks}).
    The diagram shows the Fast-WAM-Joint configuration; text conditioning of Geometry DiT is omitted for clarity.}
    \label{fig:architecture}
\end{figure*}

We introduce \textbf{AuxGeoWAM}, which adds an auxiliary geometry denoising task to the original video and action objectives (\cref{fig:recipe,fig:architecture}).
Within a mixture-of-transformers (MoT) architecture~\cite{liang2025mot}, a separate geometry diffusion transformer (Geometry DiT) uses features from the video stream to denoise XYZ point maps for current and future frames~\cite{xu2026pointdit}.
The connection is one-way throughout training: Geometry DiT can attend to visual features, but neither the video nor the action stream can attend to geometry tokens.
Through this connection, gradients from the geometry loss flow back into the video stream, shaping the visual features used for action generation.
At deployment, we remove Geometry DiT, and the backbone generates actions using its original inputs and \mbox{inference procedure}.
\looseness=1 %

In simulation, we use the Fast-WAM-Joint architecture for AuxGeoWAM.
For the real-world experiments, we initialize the backbone from a pretrained LingBot-VA checkpoint and fine-tune it on G1 demonstrations.
On the main simulation benchmarks, AuxGeoWAM achieves 99.25\% success on LIBERO~\cite{liu2023libero} and 93.17\% on RoboTwin~2.0~\cite{chen2025robotwin} (\cref{tab:main_results}).
On LIBERO-Plus~\cite{fei2025libero}, the LIBERO-trained policy outperforms Fast-WAM-Joint by 6.35 percentage points without adaptation (\cref{tab:libero_plus}).
On RoboTwin, AuxGeoWAM outperforms the same baseline by 6.80 points on Random scenes when both are trained only on Clean demonstrations (\cref{tab:clean_to_random}).
On four real-world pick-and-place tasks, AuxGeoWAM achieves 75.0\% success without depth at deployment, 22.5 percentage points above the strongest baseline evaluated (\cref{fig:real_world_results}(c)).
In a ten-task RoboTwin ablation with the three RGB views held fixed, mean success rises from 64.75\% without geometry supervision to 73.20\% with ground-truth XYZ supervision from all three views (\cref{tab:camera_geometry_ablation}).

\begin{table}[!t]
    \centering
    \caption{\textbf{VGGT-$\Omega$ depth error on RoboTwin~2.0.}
    Mean absolute error (MAE) and absolute relative error (AbsRel) over all 50 tasks after per-frame scale alignment.
    See Appendix~\ref{sec:teacher_depth} (Table~\ref{tab:vggt_depth_quality}) for the protocol and full results.}
    \label{tab:teacher_depth_summary}
    \small
    \setlength{\tabcolsep}{3pt}
    \renewcommand{\arraystretch}{1.12}
    \begin{tabularx}{\columnwidth}{l*{4}{>{\centering\arraybackslash}X}}
        \toprule
        & \multicolumn{2}{c}{MAE (cm)} & \multicolumn{2}{c}{AbsRel (\%)} \\
        \cmidrule(lr){2-3}\cmidrule(lr){4-5}
        View & Clean & Random & Clean & Random \\
        \midrule
        Head        & 5.08 & 2.93 &  6.98 &  4.52 \\
        Left wrist  & 5.02 & 4.63 & 17.76 & 17.65 \\
        Right wrist & 6.45 & 5.11 & 21.50 & 18.48 \\
        \bottomrule
    \end{tabularx}
\end{table}
\AddToHookNext{build/column/before}{\setlength{\textfloatsep}{10pt}}

Our main contributions are as follows:
\begin{itemize}[topsep=3pt plus 1pt,itemsep=4pt plus 3pt]
    \item \textbf{Auxiliary geometry for WAM training.} AuxGeoWAM adds a training-only geometry diffusion transformer that denoises current and future XYZ point maps conditioned on video features. Fixed one-way attention lets the geometry loss update those features without exposing geometry tokens to the video or action stream. The branch is removed at deployment, preserving the original policy inputs and inference procedure.
    \item \textbf{Manipulation performance in simulation and on hardware.} With Fast-WAM-Joint as the backbone, AuxGeoWAM achieves 99.25\% success on LIBERO and 93.17\% on RoboTwin~2.0. With LingBot-VA, it achieves 75.0\% success across four real-world pick-and-place tasks, 22.5 percentage points above the strongest evaluated baseline.
    \item \textbf{Generalization in simulation and robustness on hardware.} AuxGeoWAM outperforms Fast-WAM-Joint by 6.35 percentage points on LIBERO-Plus and by 6.80 points on RoboTwin Random scenes after Clean-only training. Without retraining, it achieves 67.5\% success when the tabletop is lowered by 6\,cm and 68.75\% when its texture is changed at the original height (\cref{fig:tabletop_robustness}).
    \item \textbf{Controlled analysis of geometric supervision.} With the same three RGB inputs, adding wrist targets to head-only supervision lowers success with VGGT-$\Omega$ features but improves it with ground-truth XYZ. On ten RoboTwin tasks, supervising all three views with ground-truth XYZ raises mean success from 64.75\% to 73.20\% relative to training without geometry supervision.
\end{itemize}

%% file: sec/3_method.tex
\section{Method}
\label{sec:method}

\subsection{Problem Formulation and Overview}
\label{sec:problem_formulation}

We learn a language-conditioned manipulation policy $\pi_\theta$ from robot demonstrations.
At decision time $t$, the policy receives a task instruction $\ell$ and the observations $\mathcal{O}_t$ available to the backbone up to that step, including RGB images and robot state.
It predicts an action chunk $\mathbf{A}_t=(a_t,\ldots,a_{t+H-1})$ consisting of $H$ robot control commands.
During training, the demonstrated actions and subsequent RGB frames serve as prediction targets for the backbone's video--action objective, denoted by $\mathcal{L}_{\mathrm{WAM}}$.
The recorded future frames are not supplied as observations at deployment.

As shown in \cref{fig:architecture}, AuxGeoWAM retains $\mathcal{L}_{\mathrm{WAM}}$ and adds an auxiliary geometry denoising objective.
Within the mixture-of-transformers (MoT) architecture~\cite{liang2025mot}, a separate geometry diffusion transformer (Geometry DiT) uses features from the video stream to denoise current and future XYZ point maps for each supervised view.
At deployment, we remove Geometry DiT. The trained backbone generates actions using its original observation inputs and decoding procedure, without requiring depth images or XYZ point maps.

\subsection{Geometry DiT: Point-Map Denoising}
\label{sec:geometry_branch}

Following PointDiT~\cite{xu2026pointdit}, Geometry DiT models XYZ point maps directly in coordinate space, without a separate geometry autoencoder.
For each supervised view, we back-project valid depth pixels using the camera intrinsics. Each entry in the resulting point map stores the 3D position of a scene point in that camera's coordinate frame.
To form the clean denoising targets, we subtract a fixed centroid for each camera and divide all three coordinates by a single camera-specific scale (\cref{sec:supp_training}).
The supervised views need not cover all RGB inputs: for example, head-camera depth can provide targets for a policy that also observes wrist-camera RGB.

We train Geometry DiT with a flow matching loss on XYZ point maps.
Before patch embedding, we add noise to the normalized coordinates, using the same sampled noise level $\sigma$ for all current and future geometry blocks in each example.
Let $\mathbf{G}_i$ be the clean point-map block at temporal index $i$ and $\epsilon_i$ a standard Gaussian noise tensor of the same shape. With $\tau=1-\sigma\in(0,1)$ denoting the clean-signal coefficient during denoising training, the noisy input is
\begin{equation}
    \mathbf{G}_{\tau,i}
    =\tau\mathbf{G}_i+(1-\tau)\epsilon_i.
    \label{eq:geometry_corruption}
\end{equation}
We split each noisy map into spatial patches and linearly project them into geometry tokens. Geometry DiT processes these tokens with its own transformer parameters, conditioned on the noise level, the task instruction embedding, and the visual features permitted by the attention mask.
Its output head maps the tokens back to XYZ coordinates, yielding an estimate $\widehat{\mathbf{G}}_i$ of the clean block $\mathbf{G}_i$. Invalid pixels do not contribute to the geometry loss. The next section specifies the context available to each block.

\begin{figure}[t]
    \centering
    \includegraphics[width=\columnwidth]{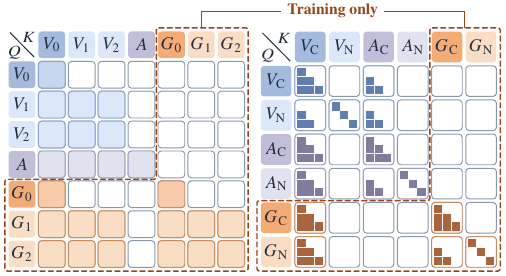}
    \caption{\textbf{AuxGeoWAM training attention masks.} The panels show the masks after adding Geometry DiT to Fast-WAM-Joint (left) and LingBot-VA (right). Rows are queries and columns are keys. Geometry can read video features, but video and action cannot read geometry.}
    \label{fig:attention_masks}
\end{figure}

\input{sec/table_main_results}

\subsection{Asymmetric Cross-Branch Attention}
\label{sec:asymmetric_attention}

AuxGeoWAM retains the backbone's original attention mask over video and action tokens and extends it with geometry queries and keys (\cref{fig:attention_masks}).
The added connections are one-way: geometry queries can attend to visual features, but not to action tokens; neither video nor action queries can attend to geometry tokens.
The XYZ denoising loss can thus update the visual features used for action generation through backpropagation, without introducing a forward path from geometry tokens to the policy.

The one-way connection is the same in both variants of AuxGeoWAM, but the training scheme determines which time steps a geometry block can attend to.
With the Fast-WAM-Joint backbone (\cref{fig:attention_masks}, left), the current geometry block $G_0$ attends only to the current video block $V_0$ and itself.
Under joint denoising, future geometry blocks such as $G_1$ and $G_2$ can attend to all current and future video and geometry blocks.
With the LingBot-VA backbone (\cref{fig:attention_masks}, right), we use causal teacher forcing.
Within the attention window, a noisy geometry block at index $i$ can read video conditioning blocks at indices $j \le i$, but geometry conditioning blocks only at $j < i$.
It can also attend to its own noisy tokens.
Thus, the block can use visual evidence from the current step without seeing the clean geometry it is trained to recover.

\subsection{Training Objective and Inference}
\label{sec:training_objective}

\textbf{Training objective.} For samples with point-map supervision, we use the clean XYZ coordinates as denoising targets for Geometry DiT and add the resulting geometry loss to the backbone's original video--action objective:
\begin{equation}
    \mathcal{L}_{\mathrm{total}}
    =\mathcal{L}_{\mathrm{WAM}}
    +\lambda_{\mathrm{geo}}\mathcal{L}_{\mathrm{geo}}.
    \label{eq:total_objective}
\end{equation}
The geometry flow matching loss $\mathcal{L}_{\mathrm{geo}}$ is computed only over valid coordinates, and $\lambda_{\mathrm{geo}}$ sets its weight.
Appendix~\ref{sec:sim_training_details} describes how we compute this loss from the predicted XYZ coordinates.
For samples without point-map supervision, we optimize only $\mathcal{L}_{\mathrm{WAM}}$.

\textbf{Inference.} Because neither the video nor the action stream reads geometry tokens, we can remove Geometry DiT, its tokens, and its dedicated projections at inference.
The trained backbone then generates actions using its original inputs and decoding procedure.

%% file: sec/table_main_results.tex
\begin{table*}[t]
    \centering
    \caption{\textbf{Manipulation success rates (\%) on LIBERO and RoboTwin~2.0.}
    Bold indicates the best score in each column across both groups; a dash indicates an unreported result.
    P.T.\ indicates whether the policy was pretrained on robot action data; visual or video pretraining alone does not count.
    AuxGeoWAM adds auxiliary geometry denoising to Fast-WAM-Joint during training.}
    \label{tab:main_results}
    \small
    \setlength{\tabcolsep}{4pt}
    \renewcommand{\arraystretch}{1.12}
    \definecolor{resultgroup}{HTML}{EEF1F7}
    \newcommand{\benchdivider}{\color{black}\vrule width .35pt}
    \begin{tabularx}{\textwidth}{lc*{5}{>{\centering\arraybackslash}X}!{\benchdivider}*{3}{>{\centering\arraybackslash}X}}
        \toprule
        & & \multicolumn{5}{c!{\benchdivider}}{LIBERO} & \multicolumn{3}{c}{RoboTwin 2.0} \\
        \cmidrule(lr){3-7}\cmidrule(lr){8-10}
        Model & P.T. & Object & Goal & Spatial & Long & Avg. & Clean & Random & Avg. \\
        \midrule
        \rowcolor{resultgroup}
        \multicolumn{10}{l}{\textbf{VLA policies}} \\
        $\pi_{0.5}$~\cite{intelligence2025pi_} & $\checkmark$ & 98.20 & 98.00 & 98.80 & 92.40 & 96.90 & 42.98 & 43.84 & 43.41 \\
        Spatial Forcing~\cite{li2026spatial} & $\checkmark$ & 99.60 & 98.80 & 99.40 & 96.00 & 98.50 & \multicolumn{1}{c}{--} & \multicolumn{1}{c}{--} & \multicolumn{1}{c}{--} \\
        X-VLA~\cite{zheng2026x} & $\checkmark$ & 98.60 & 97.80 & 98.20 & 97.60 & 98.10 & 72.80 & 72.84 & 72.82 \\
        \midrule
        \rowcolor{resultgroup}
        \multicolumn{10}{l}{\textbf{World action models}} \\
        WorldVLA~\cite{cen2025worldvla} & $\times$ & 96.20 & 83.40 & 87.60 & 60.00 & 81.80 & 42.50 & 32.20 & 37.35 \\
        Motus~\cite{bi2026motus} & $\checkmark$ & 99.80 & 96.60 & 96.80 & 97.60 & 97.70 & 88.66 & 87.02 & 87.84 \\
        X-WAM~\cite{guo2026unified} & $\checkmark$ & \multicolumn{1}{c}{--} & \multicolumn{1}{c}{--} & \multicolumn{1}{c}{--} & \multicolumn{1}{c}{--} & \multicolumn{1}{c!{\benchdivider}}{--} & 89.80 & 90.70 & 90.25 \\
        Fast-WAM~\cite{yuan2026fast} & $\times$ & \textbf{100.00} & 97.00 & 98.20 & 95.20 & 97.60 & 91.88 & 91.78 & 91.80 \\
        Fast-WAM-Joint~\cite{yuan2026fast} & $\times$ & 99.40 & 98.20 & \textbf{99.60} & 96.80 & 98.50 & 90.84 & 90.32 & 90.60 \\
        LingBot-VA~\cite{li2026causal} & $\checkmark$ & 99.60 & 97.20 & 98.50 & 98.50 & 98.50 & 92.90 & 91.50 & 92.20 \\
        4D-WAM~\cite{yang20264d} & $\times$ & 99.50 & 98.60 & 98.80 & 97.40 & 98.60 & 91.92 & 90.76 & 91.34 \\
        WAM4D~\cite{li2026wam4d} & $\checkmark$ & \multicolumn{1}{c}{--} & \multicolumn{1}{c}{--} & \multicolumn{1}{c}{--} & \multicolumn{1}{c}{--} & \multicolumn{1}{c!{\benchdivider}}{--} & \textbf{93.80} & 89.90 & 91.80 \\
        GeoSem-WAM~\cite{ma2026geosem} & $\times$ & \textbf{100.00} & 98.20 & 99.00 & 97.00 & 98.55 & 92.94 & 92.14 & 92.52 \\
        MECo-WAM~\cite{zhang2026learning} & $\times$ & \textbf{100.00} & 98.20 & 98.80 & 95.80 & 98.20 & 93.26 & 91.98 & 92.62 \\
        RGF-WAM~\cite{xu2026relational} & $\times$ & \textbf{100.00} & 98.60 & 99.40 & 96.60 & 98.65 & 92.92 & 92.50 & 92.71 \\
        \addlinespace[1.5pt]
        \rowcolor[HTML]{FFF1E6}
        \textbf{AuxGeoWAM (ours)} & $\times$ & 99.60 & \textbf{99.20} & \textbf{99.60} & \textbf{98.60} & \textbf{99.25} & \textbf{93.80} & \textbf{92.54} & \textbf{93.17} \\
        \bottomrule
    \end{tabularx}
\end{table*}

%% file: sec/4_experiments.tex
\section{Experiments}
\label{sec:experiments}

\noindent\begin{minipage}{\columnwidth}
    \small
    \makeatletter
    \newcommand{\expentry}[1]{\@dottedtocline{2}{0pt}{2.2em}%
        {\hyperref[#1]{\numberline{\ref*{#1}}\nameref*{#1}}}%
        {\hyperref[#1]{\pageref*{#1}}}}
    \makeatother
    \expentry{sec:experimental_setup}
    \expentry{sec:main_results}
    \expentry{sec:generalization}
    \expentry{sec:real_world_experiments}
    \expentry{sec:real_world_robustness}
    \expentry{sec:ablation}
\end{minipage}\par

\subsection{Experimental Setup}
\label{sec:experimental_setup}

We test whether auxiliary XYZ supervision during training improves manipulation performance.
At test time, we remove the geometry branch and its dedicated projections, leaving each backbone's original inputs and inference procedure unchanged.

On LIBERO~\cite{liu2023libero} and RoboTwin~2.0~\cite{chen2025robotwin}, we build AuxGeoWAM on the Fast-WAM-Joint architecture.
For the main benchmark comparison in Table~\ref{tab:main_results}, we use the published Fast-WAM-Joint results~\cite{yuan2026fast} as the baseline without auxiliary geometry supervision.
We construct XYZ targets by back-projecting simulator ground-truth depth using camera calibration.
We train AuxGeoWAM for 30,000 steps on each benchmark's demonstrations without initializing from a pretrained robot policy.
The learning rate decays from $10^{-4}$ to $10^{-6}$ on a cosine schedule.
The global batch size is 128 for LIBERO and 1,024 for RoboTwin~2.0.
We follow each benchmark's official trial counts and evaluate both Clean and Random conditions on RoboTwin~2.0.

We compare AuxGeoWAM, LingBot-VA~\cite{li2026causal}, and $\pi_{0.5}$~\cite{intelligence2025pi_} on four pick-and-place tasks with the G1 robot.
AuxGeoWAM and the LingBot-VA baseline start from the same pretrained LingBot-VA backbone.
All three policies follow the same two-stage training schedule, with a learning rate of $10^{-5}$ and a global batch size of 128 in both stages.
Only AuxGeoWAM uses auxiliary geometry supervision, and only in the second stage: we construct XYZ targets from measured head-camera depth and the corresponding camera calibration.

\subsection{Simulation Benchmark Results}
\label{sec:main_results}

\experimentparagraph{Results on LIBERO.}
AuxGeoWAM succeeds in 1,985 of 2,000 trials (\textbf{99.25\%}), compared with 98.50\% reported for Fast-WAM-Joint (\Cref{tab:main_results}).
It matches Fast-WAM-Joint on Spatial and improves on the other three suites.
The largest gain is on LIBERO-Long, where success rises from 96.80\% to 98.60\%.

\experimentparagraph{Results on RoboTwin 2.0.}
AuxGeoWAM achieves 93.80\% success on Clean scenes and 92.54\% on Random scenes, exceeding Fast-WAM-Joint by 2.96 and 2.22 percentage points, respectively.
Its average success rate of \textbf{93.17\%} is 2.57 points above the reported Fast-WAM-Joint average.
On both benchmarks, AuxGeoWAM ranks first in average success rate among the methods in \Cref{tab:main_results}.

\subsection{Generalization in Simulation}
\label{sec:generalization}

\experimentparagraph{Generalization to LIBERO-Plus.}
We evaluate the 28,500-step LIBERO-trained AuxGeoWAM checkpoint on LIBERO-Plus~\cite{fei2025libero} without adaptation (\cref{tab:libero_plus}), comparing against Fast-WAM-Joint, Fast-WAM, and 4D-WAM with equal weighting across the seven perturbation categories.

\begin{table*}[t]
    \centering
    \caption{\textbf{Generalization to LIBERO-Plus.}
    We report success rates (\%) for LIBERO-trained policies evaluated without adaptation.
    We evaluate the official non-joint Fast-WAM policy and use our retrained Fast-WAM-Joint as the baseline.
    Both 4D-WAM and AuxGeoWAM use the Fast-WAM-Joint backbone architecture.
    Avg.\ is the unweighted mean across the seven perturbation categories. Bold marks the best score in each column.}
    \label{tab:libero_plus}
    \small
    \setlength{\tabcolsep}{2pt}
    \renewcommand{\arraystretch}{1.12}
    \begin{tabularx}{\textwidth}{l*{8}{>{\centering\arraybackslash}X}}
        \toprule
        Model & Camera & Robot & Language & Light & Background & Noise & Layout & Avg. \\
        \midrule
        Fast-WAM~\cite{yuan2026fast} & 15.57 & 44.06 & 68.45 & 78.98 & 52.23 & 38.79 & 61.57 & 51.38 \\
        Fast-WAM-Joint~\cite{yuan2026fast} & 44.72 & 58.52 & 88.16 & 92.29 & \textbf{58.09} & 56.03 & \textbf{80.79} & 68.37 \\
        4D-WAM~\cite{yang20264d} & \textbf{45.15} & 64.26 & 90.63 & 94.29 & 57.71 & 69.08 & 79.21 & 71.48 \\
        \addlinespace[1.5pt]
        \rowcolor[HTML]{FFF1E6}
        \textbf{AuxGeoWAM} & 42.84 & \textbf{71.81} & \textbf{94.40} & \textbf{94.83} & 56.69 & \textbf{82.01} & 80.46 & \textbf{74.72} \\
        \bottomrule
    \end{tabularx}
\end{table*}

\begin{figure*}[t]
    \centering
    \newcommand{\forecastlabel}[2]{\textbf{#1}\enspace{\footnotesize$(#2)$}}
    {\small\sffamily\setlength{\tabcolsep}{0pt}
    \begin{tabular*}{\textwidth}{@{\extracolsep{\fill}}cccc@{}}
        \forecastlabel{Observed input}{t} & \forecastlabel{Fast-WAM-Joint}{t+16} &
        \forecastlabel{AuxGeoWAM}{t+16} & \forecastlabel{Demo reference}{t+16} \\[2pt]
        \includegraphics[height=.225\textwidth]{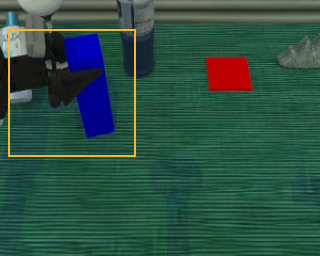} &
        \includegraphics[height=.225\textwidth]{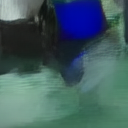} &
        \includegraphics[height=.225\textwidth]{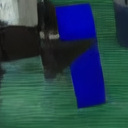} &
        \includegraphics[height=.225\textwidth]{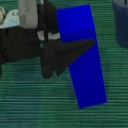} \\
        \addlinespace[5pt]
        \includegraphics[height=.225\textwidth]{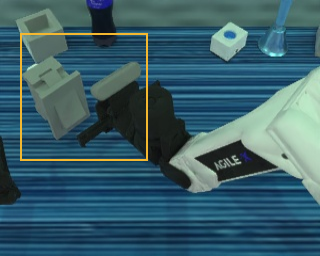} &
        \includegraphics[height=.225\textwidth]{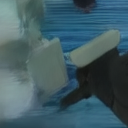} &
        \includegraphics[height=.225\textwidth]{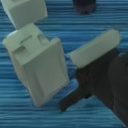} &
        \includegraphics[height=.225\textwidth]{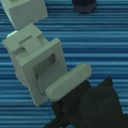} \\
    \end{tabular*}\par}
    \caption{\textbf{Head-camera RGB forecasts on randomized RoboTwin~2.0 demonstrations.}
    Top: block handover; bottom: switch turning. Yellow boxes mark the $128\times128$ crops shown in the other columns. The last column is a frame from the recorded demonstration, not a rollout under either policy's predicted actions.}
    \label{fig:random_rgb_forecasts}
\end{figure*}

AuxGeoWAM achieves the highest average success rate in Table~\ref{tab:libero_plus} (\textbf{74.72\%}), exceeding our retrained Fast-WAM-Joint baseline by 6.35 percentage points and 4D-WAM by 3.24 points.
Compared with Fast-WAM-Joint, AuxGeoWAM improves under changes in robot initial state, language instructions, lighting, and sensor noise.
The largest gain is under sensor noise, where success rises from 56.03\% to 82.01\% (+25.98 percentage points), followed by changes in the robot's initial state (+13.29 points).

\begin{table}[!b]
    \centering
    \captionsetup{justification=raggedright,singlelinecheck=false,skip=4pt}
    \caption[RoboTwin~2.0: Clean-to-Random generalization]{\textbf{RoboTwin~2.0: Clean-to-Random generalization.}\newline
    Avg.\ is the mean success rate (\%) across both conditions.
    Only the first row is from the \href{https://robotwin-platform.github.io/leaderboard.html}{\textcolor{black}{official leaderboard}}.}
    \label{tab:clean_to_random}
    \small
    \setlength{\tabcolsep}{4pt}
    \renewcommand{\arraystretch}{1.12}
    \begin{tabularx}{\columnwidth}{l*{3}{>{\centering\arraybackslash}X}}
        \toprule
        Model & Clean & Random & Avg. \\
        \midrule
        Fast-WAM (leaderboard) & 77.76 & 1.92 & 39.84 \\
        \midrule
        Fast-WAM & 79.12 & 1.46 & 40.29 \\
        Fast-WAM-Joint & 81.36 & 6.66 & 44.01 \\
        \rowcolor[HTML]{FFF1E6}
        \textbf{AuxGeoWAM} & \textbf{87.82} & \textbf{13.46} & \textbf{50.64} \\
        \bottomrule
    \end{tabularx}
\end{table}

\experimentparagraph{Clean-to-Random generalization on RoboTwin~2.0.}
In a separate experiment from \cref{tab:main_results}, we train only on Clean demonstrations: 50 per task across all 50 tasks (2,500 in total).
We train Fast-WAM (action only), Fast-WAM-Joint (joint video and action denoising), and AuxGeoWAM for 30,000 steps with a global batch size of 256.

We evaluate the final checkpoints without adaptation on 100 trials per task in each condition. Clean provides an in-domain reference; Random tests the same policies in randomized scenes not used for training (\cref{fig:clean_random_scenes}).

AuxGeoWAM achieves the highest success rate among the methods in Table~\ref{tab:clean_to_random} in both conditions.
On unseen Random scenes, it reaches \textbf{13.46\%}, compared with 6.66\% for Fast-WAM-Joint (+6.80 percentage points).
On the in-domain Clean split, it reaches \textbf{87.82\%}, compared with 81.36\% (+6.46 points).

\Cref{fig:random_rgb_forecasts} compares forecasts given identical three-view RGB observations, robot state, instruction, noise seed, and 10 denoising steps. Neither model receives future demonstration frames or actions.
At $t+16$, the lower edge of the blue block and the gripper fingers remain distinct in the AuxGeoWAM handover forecast but blur together in the Fast-WAM-Joint forecast. In the switch example, the switch housing and the adjacent gripper finger are more clearly defined with auxiliary geometry.

\begin{figure*}[t]
    \centering
    \includegraphics[width=\textwidth]{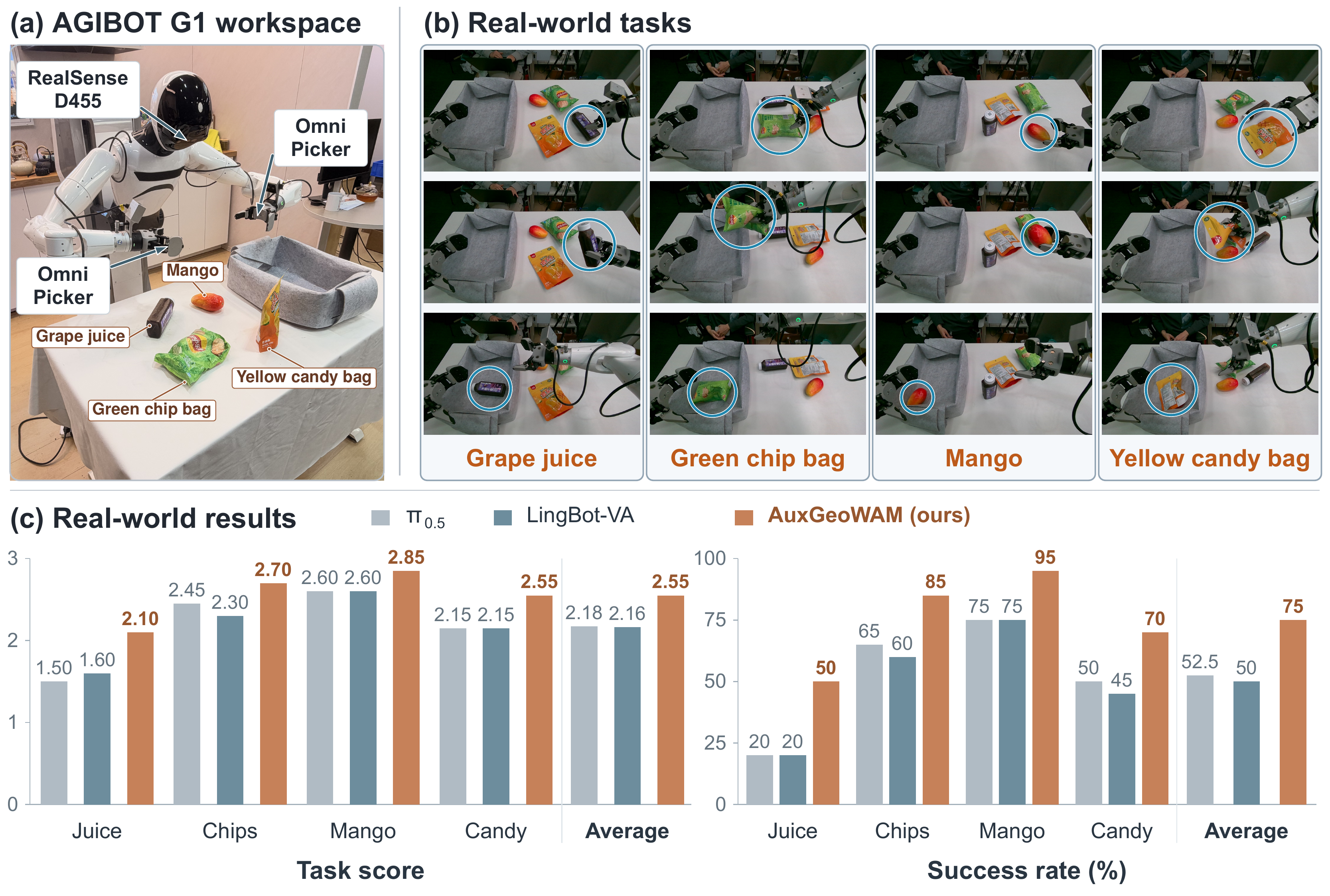}
    \caption{\textbf{Real-world setup, tasks, and policy performance.}
    (a) AGIBOT G1 workspace and the four target products.
    (b) Each column shows three frames from a single training demonstration, not an evaluation rollout.
    From top to bottom, the robot approaches the target (blue circle), picks it up, and places it in the felt bag.
    (c) Mean cumulative score (left, 0--3) and full-task success rate (right, \%) for each policy, based on 20 trials per task.
    ``Average'' gives each of the four tasks equal weight.}
    \label{fig:real_world_setup}
    \label{fig:real_world_results}
\end{figure*}

\subsection{Real-World Manipulation Results}
\label{sec:real_world_experiments}

We evaluate the three policies from \cref{sec:experimental_setup} on four G1 pick-and-place tasks (\cref{fig:real_world_setup}).
In each trial, the right arm must pick up the instructed product---grape juice, chips, mango, or candy---and place it in a felt bag.
We randomize object positions and orientations; for example, the juice bottle may start upright or on its side.
Each policy runs 20 trials per product. The cumulative score (0--3) awards one point for approaching or attempting to grasp the correct product, one for lifting it, and one for placing it in the bag.
Full-task success requires both pickup and placement of the correct product.
Appendix~\ref{sec:real_world_details} provides the training and evaluation details.

\begin{figure*}[!t]
    \centering
    \includegraphics[width=\textwidth]{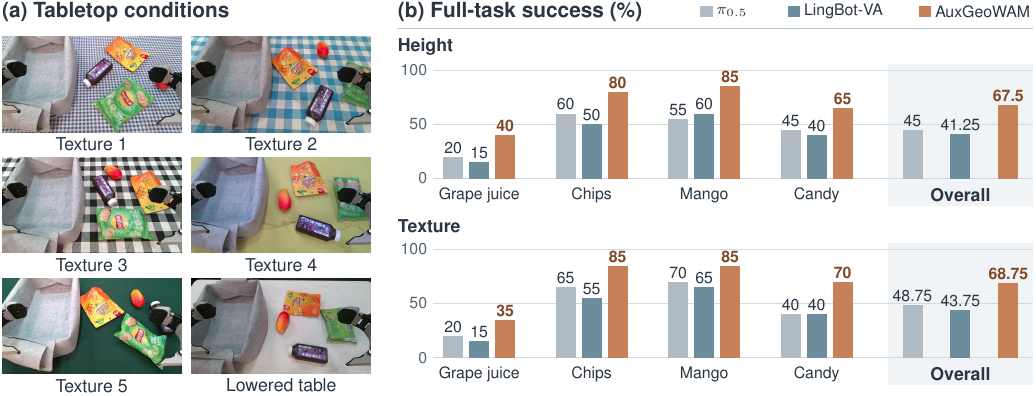}
    \caption{\textbf{Real-world robustness to changes in tabletop height and texture.}
    (a) Head-camera views of the five surface textures and the lowered tabletop (bottom right).
    (b) Full-task success rates for the height test (top) and texture test (bottom).
    \emph{Overall} pools all 80 trials per policy and condition. Clean success rates are shown in \cref{fig:real_world_results}(c).}
    \label{fig:tabletop_robustness}
\end{figure*}

\begin{table*}[t]
    \centering
    \caption{\textbf{Effect of RGB input views and geometry supervision on RoboTwin~2.0.}
    All variants are trained on the same ten tasks for five epochs (7,000 steps).
    In both view columns, \emph{Head} denotes the head camera alone and \emph{Three} denotes the head and both wrist cameras.
    All geometry-supervised variants use the same three RGB inputs; the supervision views specify which cameras provide training targets.
    A dash indicates no geometry supervision.
    \emph{Avg.} is the mean of the Clean and Random success rates; bold marks the best result for each metric.}
    \label{tab:camera_geometry_ablation}
    \small
    \setlength{\tabcolsep}{4pt}
    \renewcommand{\arraystretch}{1.12}
    \begin{tabularx}{\textwidth}{l*{6}{>{\centering\arraybackslash}X}}
        \toprule
        \multicolumn{2}{c}{Policy configuration} & \multicolumn{2}{c}{Geometry supervision} & \multicolumn{3}{c}{Success rate (\%)} \\
        \cmidrule(lr){1-2}\cmidrule(lr){3-4}\cmidrule(lr){5-7}
        Variant & RGB views & Target & Views & Clean & Random & Avg. \\
        \midrule
        Fast-WAM & Three & -- & -- & 67.50 & 62.00 & 64.75 \\
        Fast-WAM & Head & -- & -- & 57.80 & 59.10 & 58.45 \\
        \addlinespace[2pt]
        Fast-WAM + VGGT-$\Omega$ & Three & Fused tokens & Head & 72.00 & 67.90 & 69.95 \\
        Fast-WAM + VGGT-$\Omega$ & Three & Fused tokens & Three & 69.80 & 66.00 & 67.90 \\
        \addlinespace[2pt]
        AuxGeoWAM & Three & XYZ & Head & 70.90 & 69.60 & 70.25 \\
        \rowcolor[HTML]{FFF1E6}
        \textbf{AuxGeoWAM} & Three & XYZ & Three & \textbf{74.10} & \textbf{72.30} & \textbf{73.20} \\
        \bottomrule
    \end{tabularx}
\end{table*}

AuxGeoWAM completes \textbf{60 of 80 trials (75.0\%)}, compared with 50.0\% for the LingBot-VA baseline and 52.5\% for $\pi_{0.5}$ (\cref{fig:real_world_results}(c)).
This corresponds to gains of 25 percentage points over the baseline with the same pretrained backbone and 22.5 points over the strongest baseline evaluated.
AuxGeoWAM also achieves the highest mean cumulative score (\textbf{2.55 out of 3}).
It leads both baselines in score and full-task success rate on each of the four products.

\subsection{Real-World Robustness}
\label{sec:real_world_robustness}

We evaluate the three policies from \cref{sec:real_world_experiments} on the same four tasks without retraining.
We test two changes to the tabletop separately (\cref{fig:tabletop_robustness}(a)).
In the height test, we lower the tabletop from 74 to 68\,cm. In the texture test, we keep it at 74\,cm and randomize the surface texture across trials.
For each policy and product, the 20 texture trials span all five surfaces.

AuxGeoWAM retains the highest observed full-task success rate for each of the four products, both on the lowered table and with randomized textures (\cref{fig:tabletop_robustness}(b)).
It succeeds in \textbf{54 of 80 trials (67.5\%)} on the lowered table and \textbf{55 of 80 (68.75\%)} with randomized textures, compared with 60 of 80 (75.0\%) in the Clean condition.
Its overall success rate exceeds that of $\pi_{0.5}$, the stronger baseline in both tests, by 22.5 percentage points on the lowered table and 20 points in the texture test.
The largest per-product gains over the best baseline are on the mango in the height test (17 vs.\ 12 successes in 20 trials) and on the candy bag in the texture test (14 vs.\ 8 in 20).

\subsection{Ablation Study}
\label{sec:ablation}

We first evaluate the effect of adding wrist-camera RGB inputs, then hold all three RGB views fixed to compare geometry supervision targets (\cref{tab:camera_geometry_ablation}).
We select ten RoboTwin~2.0 tasks on which Fast-WAM reported relatively low success rates; Table~\ref{tab:supp_ablation_tasks} in Appendix~\ref{sec:supp_ten_task} lists their identifiers and descriptions.
We train all six variants for five epochs (7,000 steps, compared with 30,000 in the main experiments), using a global batch size of 1,024 and a cosine learning-rate schedule from $10^{-4}$ to $10^{-6}$.
We report mean success across the Clean and Random conditions.

Without geometry supervision, adding both wrist views to the head-camera RGB input raises Fast-WAM's mean success rate from 58.45\% to 64.75\%.
We therefore use the three-view baseline to assess the benefit of XYZ supervision without changing what the policy observes.
With the same RGB inputs, AuxGeoWAM reaches 70.25\% when trained to denoise head-camera XYZ point maps and 73.20\% when the targets also cover both wrists.
These gains of 5.50 and 8.45 percentage points require no additional observations at inference: simulator ground-truth depth is used only to construct the training targets.

With the three RGB inputs unchanged, adding wrist-view targets to head-view supervision raises mean success by 2.95 percentage points with ground-truth XYZ but lowers it by 2.05 points (from 69.95\% to 67.90\%) with fused features from VGGT-$\Omega$~\cite{wang2026vggt}.
As an indirect check on how well the teacher captures geometry in the wrist-camera views, \cref{tab:teacher_depth_summary} reports its mean absolute depth error in those views: 4.63--6.45\,cm even after per-frame scale alignment (Appendix~\ref{sec:teacher_depth}).
The gain with ground-truth XYZ shows that geometry in these views can benefit the policy even when the teacher features do not.

%% file: sec/2_related_work.tex
\section{Related Work}
\label{sec:related_work}

\subsection{World Action Models for Manipulation}

Video prediction can provide a plan for manipulation or a training signal for the policy. UniPi~\cite{du2023learning} generates a video plan and recovers actions through inverse dynamics. \mbox{GR-1}~\cite{wu2024gr1} pretrains on future-frame prediction, then learns to predict both images and actions from robot demonstrations. VPP and Seer use predictive visual features rather than decoded frames to infer actions~\cite{hu2024video,tian2025seer}.

VideoVLA~\cite{shen2026videovla} and Unified World Models~\cite{zhu2025uwm} couple video and action diffusion to predict both robot actions and their visual consequences.
DreamZero~\cite{ye2026world} builds on a pretrained video diffusion backbone and learns to jointly predict video and actions from heterogeneous robot data.
Motus~\cite{bi2026motus} varies the video and action denoising schedules to switch between joint prediction and inverse dynamics. Joint training need not entail joint generation at deployment: Fast-WAM~\cite{yuan2026fast} shows that video co-training can benefit control even when future video generation is skipped.
Our work asks a complementary question: with the backbone's inference procedure held fixed, can predicting 3D scene structure alongside future appearance during training further improve manipulation?
We study this question with Fast-WAM-Joint, which jointly denoises video and actions, and LingBot-VA~\cite{li2026causal}, which uses an autoregressive video--action model to incorporate new observations during closed-loop control.

\subsection{Geometry-Aware World Action Models}

Robot policies can use geometry as an observation for control~\cite{shridhar2023perceiver,ze20243d} or as a training target for visual representations~\cite{li2026spatial,li2025qdepth}.
Even without depth as input, a WAM may still need to compute geometry to select an action. PrismWAM~\cite{xin2026prismwam} starts from RGB observations but derives actions from a predicted sequence of depth maps.
MVG-WAM~\cite{chen2026mvgwam} uses simulator depth as auxiliary supervision and disables its depth decoder at deployment, yet still conditions the policy on geometric features computed from synchronized camera views.
Our aim is to improve what a policy learns from its existing observations without requiring it to acquire depth or reconstruct geometry before acting. Like GeoSem-WAM~\cite{ma2026geosem} and WAM4D~\cite{li2026wam4d}, we therefore remove the auxiliary geometry branch at deployment.

When geometry is used only during training, the choice of target determines what the model is asked to learn. 4D-WAM~\cite{yang20264d} aligns visual features with motion and destination cues from 3D trajectory fields, whereas RGF~\cite{xu2026relational} matches pairwise feature relations rather than scene coordinates.
MECo-WAM~\cite{zhang2026learning} trains a denoising expert on frozen VGGT features and gradually withdraws the policy's access to current-frame geometry during training.
Learned teachers can provide geometric supervision from RGB demonstrations alone, but errors in the geometry they recover can make policy gains difficult to interpret.
We therefore construct XYZ targets from ground-truth depth to study what coordinate prediction contributes to policy learning without relying on a teacher's reconstruction.
Following PointDiT~\cite{xu2026pointdit}, our branch denoises current and future point maps directly in coordinate space. Neither the video nor the action stream can read geometry tokens at any stage of training; instead, the denoising loss updates the visual features used for action generation.

%% file: sec/5_conclusion.tex
\section{Conclusion}
\label{sec:conclusion}

AuxGeoWAM uses an auxiliary branch to denoise current and future XYZ point maps during world action model training.
Through asymmetric attention, the geometry loss updates the backbone's visual features without making the video or action stream depend on geometry tokens.
AuxGeoWAM outperforms Fast-WAM-Joint by 0.75 percentage points on LIBERO and 2.57 points on RoboTwin~2.0.
Across four real-world pick-and-place tasks in the Clean condition, it achieves 75.0\% full-task success, 22.5 percentage points above the strongest evaluated baseline.
On ten RoboTwin tasks with the RGB inputs held fixed, extending supervision to the wrist views improves success with ground-truth XYZ but lowers it with VGGT-$\Omega$ features.
These results show that XYZ denoising can improve manipulation as a training objective: the auxiliary branch is removed at deployment, leaving the backbone's original inputs and decoding procedure unchanged.

%% file: sec/X_suppl.tex
\clearpage
\raggedbottom
\twocolumn[{\centering\Large\bfseries Appendix\par}\vspace{1em}]
\pdfbookmark[0]{Appendix}{appendix-start}
\appendix
\setcounter{table}{0}
\setcounter{figure}{0}
\renewcommand{\thetable}{S\arabic{table}}
\renewcommand{\thefigure}{S\arabic{figure}}
\renewcommand{\theHtable}{supp.\arabic{table}}
\renewcommand{\theHfigure}{supp.\arabic{figure}}

\addtocontents{toc}{\protect\setcounter{tocdepth}{2}}
\begingroup
\fontsize{9}{10}\selectfont
\renewcommand{\contentsname}{Appendix Contents}
\let\suppnumberline\numberline
\renewcommand{\numberline}[1]{\suppnumberline{#1\kern.08em.}}
\tableofcontents
\endgroup

\section{Simulation Setup and Analysis}
\label{sec:supp_training}

\subsection{Training Details}
\label{sec:sim_training_details}

The LIBERO and RoboTwin~2.0 demonstration files we used for training lack the depth observations required for XYZ supervision.
We replayed these demonstrations in their respective simulators to record paired RGB and depth images and the intrinsics and extrinsics of each camera.
In LIBERO, we discarded trajectories that failed to complete the task during replay.

We back-project each depth image using the intrinsics of its camera. The resulting XYZ point map stays in that camera's coordinate frame rather than a shared world frame.
Across LIBERO, RoboTwin~2.0, and the G1 robot experiments, we use the same per-camera normalization rule: each valid point $\mathbf{p}$ from camera $c$ is normalized as $(\mathbf{p}-\boldsymbol{\mu}_c)/s_c$.
Here $\boldsymbol{\mu}_c$ is the centroid of the valid points and $s_c$ is their mean Euclidean distance to that centroid. All three axes use the same scale.
We estimate these statistics offline, weighting episodes equally, and hold them fixed during training.
Invalid points are set to zero and excluded from the geometry loss.

\paragraph*{Geometry flow matching loss.}
Geometry DiT predicts the clean coordinates $\widehat{\mathbf{G}}_i$ rather than a velocity.
Along the linear path in \cref{eq:geometry_corruption}, the corresponding velocity residual is $(\widehat{\mathbf{G}}_i-\mathbf{G}_i)/(1-\tau)$.
We therefore weight the mean squared error over valid XYZ coordinates by $w_v/(1-\tau)^2$, where $w_v$ is the scheduler's velocity-loss weight at the sampled noise level.

For the main simulation experiments, we adopt the Fast-WAM-Joint architecture and train AuxGeoWAM directly on each benchmark's demonstrations. We do not initialize from a trained Fast-WAM-Joint checkpoint or any other pretrained robot policy.
We train for 30,000 steps and decay the learning rate from $10^{-4}$ to $10^{-6}$ with a cosine schedule.
The global batch size is 128 for LIBERO and 1,024 for RoboTwin~2.0.
In the joint mask (\cref{fig:attention_masks}, left), $V_0$ and $V_1,V_2$ represent the current ($F_0$) and future ($F_+$) video blocks in \cref{fig:architecture}, respectively. The current video block attends only to itself; each future video block attends to all video blocks. The action chunk $A$ attends to all video blocks and itself, but not to geometry.

\paragraph{Geometry DiT initialization.}
In the 30k-step experiments on both LIBERO and RoboTwin~2.0, we initialize the Geometry DiT backbone from the pretrained Wan2.2 Video DiT, matching blocks one to one. We copy weights of matching shape and linearly interpolate weights whose shapes differ.
The XYZ patch embedding and output head retain their own initial values. After initialization, the two branches do not share parameters.

\subsection{Evaluation Details}

For the AuxGeoWAM results in Table~\ref{tab:main_results}, the policy uses 10 denoising steps to predict each 32-action chunk.
On RoboTwin~2.0, it executes all 32 actions before replanning; on LIBERO, it executes only the first 10.
Evaluation trial counts follow the respective benchmark protocols.
At evaluation, the auxiliary geometry branch and its dedicated projections are removed, preserving the backbone's original observation inputs and inference procedure.

\begin{figure}[!b]
    \centering
    {\footnotesize\sffamily
    \begin{tabular}{@{}l@{\hspace{4pt}}c@{\hspace{3pt}}c@{}}
        & \textbf{Clean} & \textbf{Random} \\
        \shortstack[l]{Place can\\in basket} &
        \raisebox{-.46\height}{\includegraphics[width=.39\columnwidth]{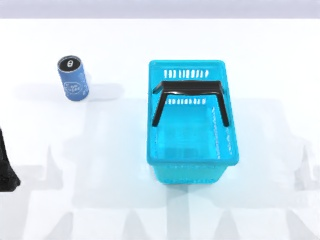}} &
        \raisebox{-.46\height}{\includegraphics[width=.39\columnwidth]{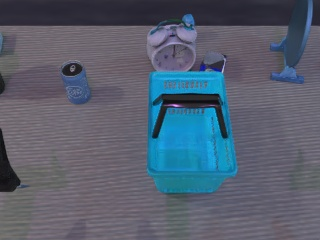}} \\[3pt]
        \shortstack[l]{Press\\stapler} &
        \raisebox{-.46\height}{\includegraphics[width=.39\columnwidth]{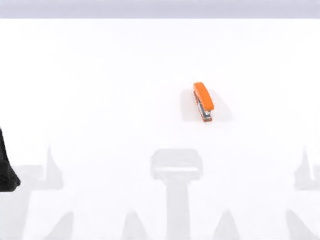}} &
        \raisebox{-.46\height}{\includegraphics[width=.39\columnwidth]{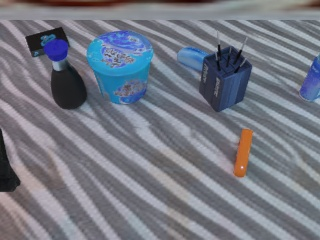}} \\
    \end{tabular}\par}
    \caption{\textbf{Clean and Random scenes on RoboTwin~2.0.} Each row shows the initial head-camera views from separate demonstrations with the same task and recorded seed. These examples illustrate the conditions in \cref{tab:clean_to_random}.}
    \label{fig:clean_random_scenes}
\end{figure}

We evaluate the LIBERO-trained policy on LIBERO-Plus without additional training or adaptation and report the unweighted mean success rate across the seven perturbation categories.
In our separate RoboTwin~2.0 generalization experiment (Table~\ref{tab:clean_to_random}), we train on Clean demonstrations only.
We evaluate without adaptation in both Clean and Random scenes, running 100 trials per task in each condition (\cref{fig:clean_random_scenes}).

\subsection{Setup for the Ten-Task Ablation}
\label{sec:supp_ten_task}

To limit the computational cost of the ablation in Table~\ref{tab:camera_geometry_ablation}, we selected ten RoboTwin~2.0 tasks on which Fast-WAM reported relatively low success rates (\cref{tab:supp_ablation_tasks}).
We trained all six variants on this subset for five epochs (7,000 steps) with a global batch size of 1,024 and a cosine learning-rate schedule from $10^{-4}$ to $10^{-6}$.
We evaluated each variant under both Clean and Random conditions. These runs are separate from the 30,000-step main experiments.

\begin{table}[htbp]
    \centering
    \caption{\textbf{RoboTwin~2.0 tasks used in the ablation.} Task identifiers follow the benchmark.}
    \label{tab:supp_ablation_tasks}
    \small
    \fontencoding{T1}\selectfont
    \renewcommand{\arraystretch}{1.12}
    \begin{tabular*}{\columnwidth}{@{}l@{\extracolsep{\fill}}p{.50\columnwidth}@{}}
        \toprule
        Task ID & Task description \tabularnewline
        \midrule
        \texttt{open\_microwave}       & \raggedright Open the microwave door. \tabularnewline
        \texttt{hanging\_mug}          & \raggedright Hang a mug on the mug rack. \tabularnewline
        \texttt{turn\_switch}          & \raggedright Toggle the switch. \tabularnewline
        \texttt{move\_stapler\_pad}    & \raggedright Move the stapler onto the pad. \tabularnewline
        \texttt{place\_can\_basket}    & \raggedright Put the can in the basket, then lift the basket. \tabularnewline
        \texttt{stack\_bowls\_three}   & \raggedright Stack three bowls. \tabularnewline
        \texttt{pick\_diverse\_bottles} & \raggedright Pick up one bottle with each arm and move each bottle to its target. \tabularnewline
        \texttt{place\_mouse\_pad}     & \raggedright Place the mouse on the mouse pad. \tabularnewline
        \texttt{place\_object\_basket} & \raggedright Put the object in the basket, then lift the basket. \tabularnewline
        \texttt{put\_object\_cabinet}  & \raggedright Open the cabinet drawer and place the object inside. \tabularnewline
        \bottomrule
    \end{tabular*}
\end{table}

\subsection{Analysis of VGGT-\texorpdfstring{$\Omega$}{Ω} Depth Errors}
\label{sec:teacher_depth}

In a separate diagnostic from the ten-task policy ablation in \cref{sec:ablation}, we compare VGGT-$\Omega$~\cite{wang2026vggt} depth predictions with simulator ground truth across all 50 RoboTwin~2.0 tasks (\cref{tab:vggt_depth_quality}).
The evaluation covers 27,500 trajectories and 145,213 three-frame windows (13,213 Clean; 132,000 Random).
We evaluate at the policy's RGB input resolutions: $256\times320$ for the head and $128\times160$ for each wrist.
We use only pixels in the \texttt{all\_valid} mask; no frame was excluded for insufficient valid pixels.

\begin{table}[!ht]
    \centering
    \caption{\textbf{VGGT-$\Omega$ depth errors on all 50 RoboTwin~2.0 tasks.}
    Per-frame alignment fits a separate scale to each depth map. The last two columns instead share a scale across three time steps, either within each camera or across all three cameras. Lower is better.}
    \label{tab:vggt_depth_quality}
    \small
    \setlength{\tabcolsep}{1.1pt}
    \renewcommand{\arraystretch}{1.12}
    \newcommand{\depthdivider}{\hspace{.6pt}{\color[gray]{.62}\vrule width .35pt}\hspace{.6pt}}
    \begin{tabular*}{\columnwidth}{@{\extracolsep{\fill}}l!{\hspace{1.5pt}}lrrr!{\depthdivider}rr@{}}
        \toprule
        & & \multicolumn{3}{c!{\depthdivider}}{Per-frame alignment} & \multicolumn{2}{c}{\shortstack{Shared-scale\\AbsRel (\%)}} \\
        \cmidrule(lr){3-5}\cmidrule(lr){6-7}
        Split & View & \shortstack[r]{AbsRel\\(\%)} & \shortstack[r]{MAE\\(mm)} & \shortstack[r]{RMSE\\(mm)} & \shortstack[r]{Per-view\\window} & \shortstack[r]{All-view\\window} \\
        \midrule
        Clean  & Head        &  6.98 & 50.8 &  76.4 &  7.08 & 18.94 \\
               & Left wrist  & 17.76 & 50.2 &  81.4 & 22.24 & 84.49 \\
               & Right wrist & 21.50 & 64.5 & 107.6 & 25.62 & 77.13 \\
        \midrule
        Random & Head        &  4.52 & 29.3 &  54.3 &  4.60 &  8.14 \\
               & Left wrist  & 17.65 & 46.3 &  78.1 & 21.19 & 51.17 \\
               & Right wrist & 18.48 & 51.1 &  90.7 & 21.62 & 55.11 \\
        \bottomrule
    \end{tabular*}
\end{table}

Each window contains nine depth maps (three cameras at three time steps). We align the same predictions in three ways: one scale per map, one per camera over time, or one for all nine maps from the same forward pass at a given resolution.
Each scale is the median ratio of ground-truth to predicted depth over valid pixels in its group.
For each split and camera, we compute errors within each frame, then average frames within each trajectory, trajectories within each task, and finally the 50 tasks, weighting each level equally. For RMSE, we take the square root before averaging frames.

Even with a separate scale per frame, wrist depth has a mean absolute error of 4.63--6.45\,cm across cameras and splits.
Absolute relative error (AbsRel) is higher for either wrist than for the head on both splits.
Requiring a single scale across cameras and time further increases wrist AbsRel: on Clean, from 17.76\% to 84.49\% for the left wrist and from 21.50\% to 77.13\% for the right.
This increase occurs on all 50 Clean tasks for both wrists; on Random it occurs on 49 of 50 tasks for the left wrist and all 50 for the right.
These aligned depth errors indicate that wrist predictions are less accurate and that the views do not consistently share a scale. The discrepancy between the depth predicted from VGGT-$\Omega$'s features and the simulator ground truth thus provides an indirect indication of how faithfully those features encode scene geometry.

\input{sec/real_world_details}

%% file: sec/real_world_details.tex
\section{Real-World Experimental Setup}
\label{sec:real_world_details}

\begin{figure*}[t]
    \centering
    \includegraphics[width=\textwidth]{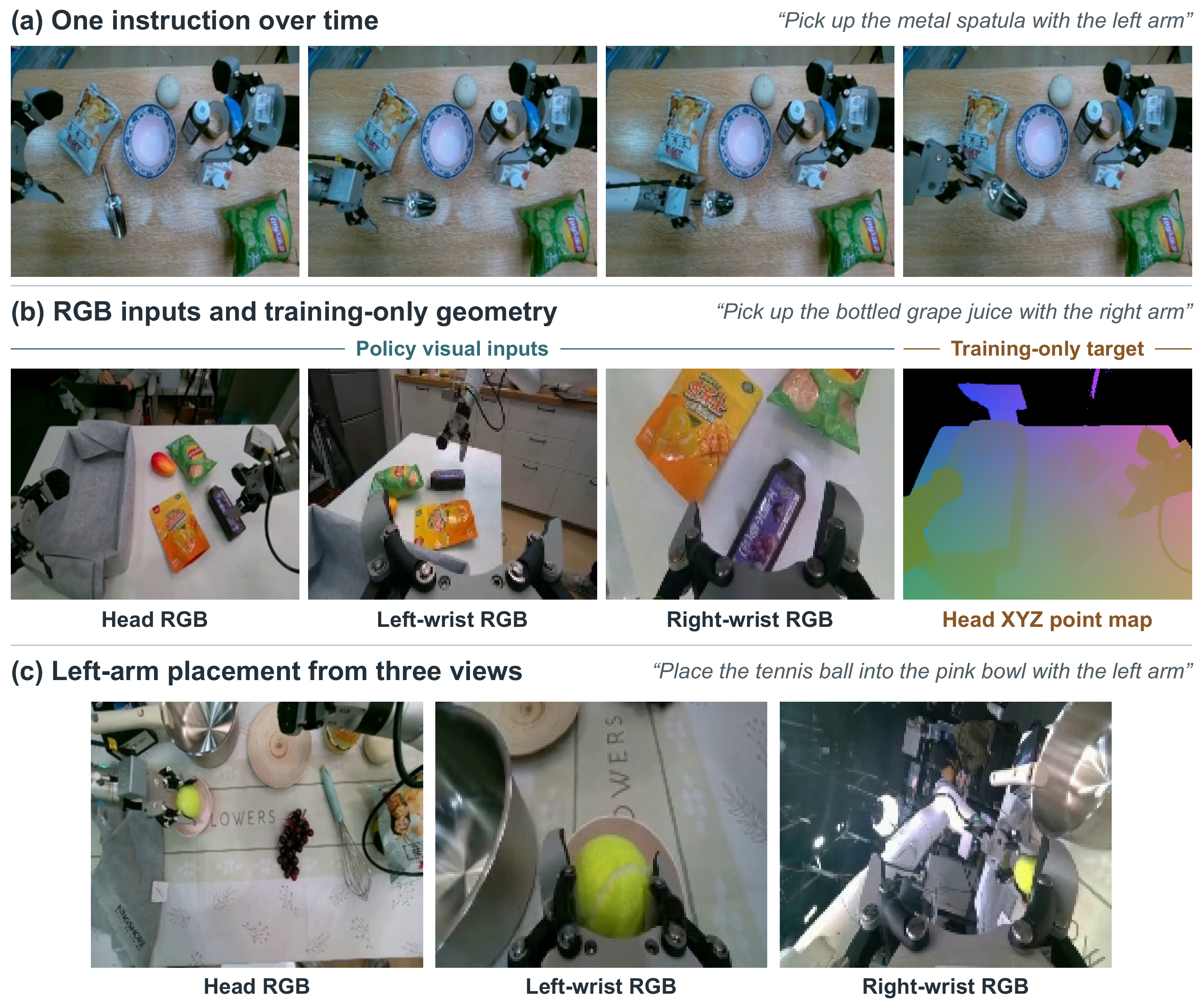}
    \caption{\textbf{Real-world training examples.}
    Each row shows a different training episode, not an evaluation rollout.
    (a) Four evenly spaced head-camera frames show the left arm picking up a metal spatula.
    (b) During a right-arm grape-juice pickup, the three RGB views are policy inputs; the head-camera XYZ map is a training-only target. Red, green, and blue encode $X$, $Y$, and $Z$, respectively; black marks invalid pixels.
    (c) Three RGB views from the same time step show the left gripper holding a tennis ball during placement into a pink bowl.}
    \label{fig:supp_training_examples}
\end{figure*}

\subsection{Data Collection}

Stage~1 uses 3,712 single-instruction episodes: 1,975 from Supermarket and 1,737 from PickPlace.
All but two of the Supermarket episodes have complete head-camera depth. These 1,973 episodes (999 pickup and 974 placement) form the stage~2 training set (\cref{tab:real_world_data_versions}).
We count pickup and placement segments separately. Because the two segments of a demonstration are not always retained together, these counts do not give the number of complete demonstrations.

\begin{table}[t]
    \centering
    \caption{\textbf{Self-collected real-world training data.}
    The second-stage set is a subset of the first-stage training set.
    The last row counts distinct instruction texts, not tasks.}
    \label{tab:real_world_data_versions}
    \small
    \setlength{\tabcolsep}{3pt}
    \begin{tabular*}{\columnwidth}{@{\extracolsep{\fill}}lrr@{}}
        \toprule
        Item & Stage 1 & Stage 2 \\
        \midrule
        Supermarket (complete head depth) & 1,973 & 1,973 \\
        Remaining episodes & 1,739 & 0 \\
        Total episodes & 3,712 & 1,973 \\
        Processed frames & 544,896 & 215,045 \\
        Distinct instruction texts & 940 & 8 \\
        \bottomrule
    \end{tabular*}
\end{table}

\begin{table*}[t]
    \centering
    \caption{\textbf{Language instructions for the four real-world evaluation tasks.} For each product, the operator issues the placement instruction only after a successful pickup.}
    \label{tab:supp_real_world_instructions}
    \small
    \setlength{\tabcolsep}{5pt}
    \renewcommand{\arraystretch}{1.08}
    \begin{tabularx}{\textwidth}{l>{\raggedright\arraybackslash}X}
        \toprule
        \rowcolor[HTML]{EEF1F7}
        \textbf{Product} & \textbf{Language instruction} \\
        \midrule
        \textbf{Bottled grape juice} & Pick up the bottled grape juice with the right arm \\
        & Place the bottled grape juice into the felt bag with the right arm \\
        \addlinespace[4pt]
        \textbf{Green potato chip bag} & Pick up the green potato chip bag with the right arm \\
        & Place the green potato chip bag into the felt bag with the right arm \\
        \addlinespace[4pt]
        \textbf{Mango} & Pick up the mango with the right arm \\
        & Place the mango into the felt bag with the right arm \\
        \addlinespace[4pt]
        \textbf{Yellow bag of candy} & Pick up the yellow bag of candy with the right arm \\
        & Place the yellow bag of candy into the felt bag with the right arm \\
        \bottomrule
    \end{tabularx}
\end{table*}

The four evaluation products have the same destination, a felt bag, but differ in shape, pose, and packaging. Their approximate dimensions (length $\times$ width $\times$ height, in cm) are $16 \times 6 \times 3.5$ for the juice bottle, $22 \times 15 \times 5$ for the green potato chip bag, $11 \times 6 \times 5$ for the mango, and $20 \times 15 \times 6$ for the yellow candy bag. For the candy bag, 6\,cm is the height at its taller side.
The juice bottle can stand upright or lie flat; in the latter pose, the gripper must approach close to the tabletop while maintaining clearance. The mango presents a curved grasping surface, and the candy packaging is stiffer than the chip bag.

\begin{figure*}[t]
    \centering
    \includegraphics[width=\textwidth]{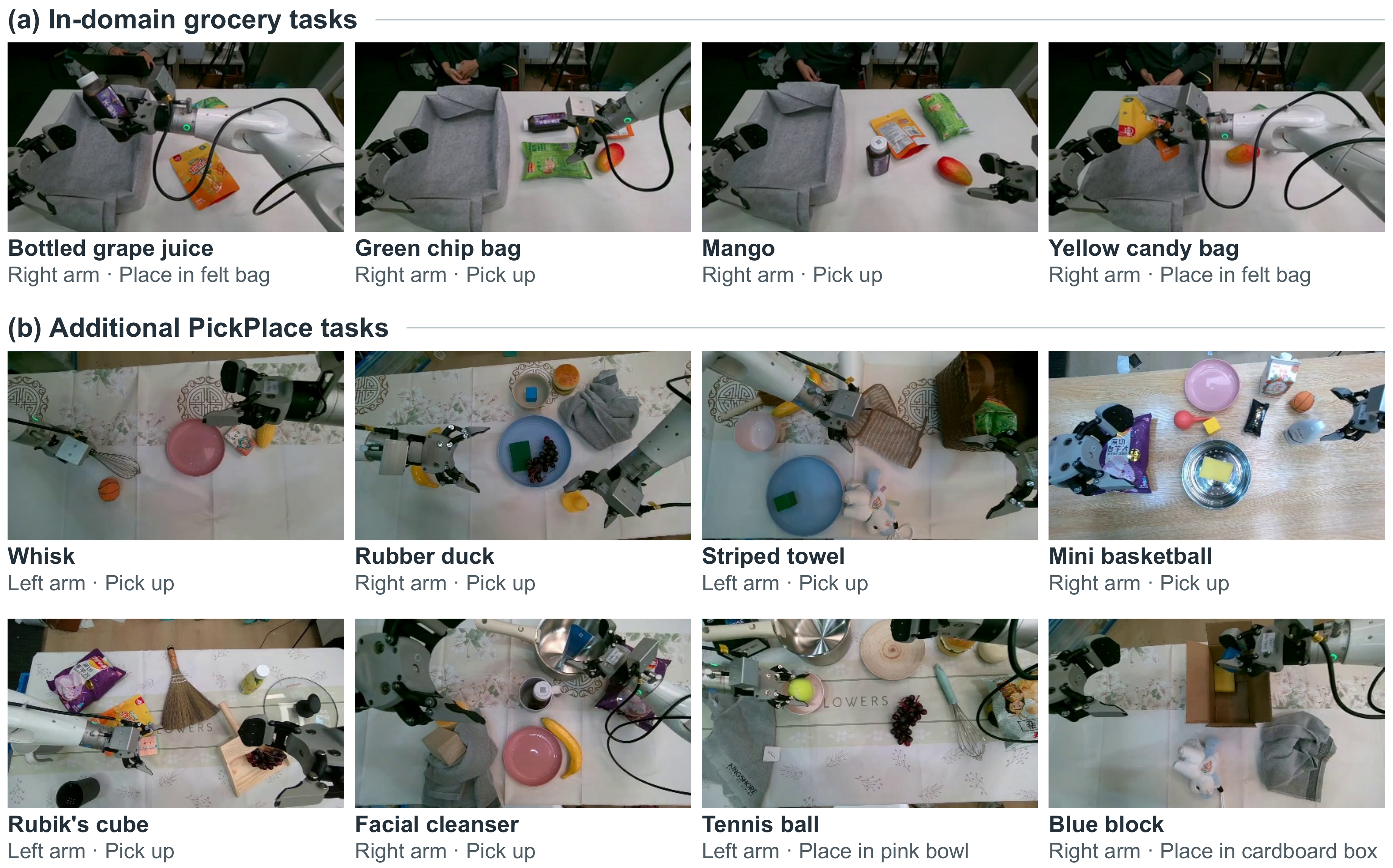}
    \caption{\textbf{Task diversity in the real-world training data.}
    (a) Pickup or placement instructions for the four in-domain grocery products.
    (b) Eight additional PickPlace examples with different objects, arms, and placement targets.
    Each panel shows one head-camera frame from a distinct training episode. Labels summarize the recorded instruction, not the outcome.}
    \label{fig:supp_task_diversity}
\end{figure*}

Each of the four grocery products has two right-arm instructions: one for pickup and one for placement in the felt bag (\cref{tab:supp_real_world_instructions}; \cref{fig:supp_task_diversity}(a)).
The additional PickPlace episodes cover other objects, both arms, and placements into a bowl or a box (\cref{fig:supp_task_diversity}(b)).
For example, \cref{fig:supp_training_examples}(a) follows the left arm as it picks up a metal spatula.

\subsection{Two-Stage Training and Deployment Inputs}

The G1 recordings contain RGB images from the head and both wrist cameras, language instructions, end-effector poses for both arms, and gripper trajectories.
All three policies---$\pi_{0.5}$, LingBot-VA, and AuxGeoWAM---use all three RGB views during training and deployment, regardless of which arm performs the task.
For geometry supervision, we use only the measured head-camera depth. We process the RGB-aligned depth with LingBot-Depth and back-project it using the head-camera intrinsics to obtain XYZ targets in the head-camera coordinate frame. Neither wrist camera supplies a depth target.
\Cref{fig:supp_training_examples}(b) shows the three RGB inputs and the corresponding head-camera XYZ target for a right-arm pickup; panel~(c) shows the three RGB views during a left-arm placement.

LingBot-VA and AuxGeoWAM start from the same pretrained LingBot-VA backbone, while $\pi_{0.5}$ starts from its own pretrained checkpoint.
In stage~1, we train all three policies on the full set of 3,712 episodes for 10,000 steps using their original objectives, without auxiliary geometry supervision.
In stage~2, we fine-tune all three policies for another 10,000 steps on the 1,973-episode Supermarket subset. Only AuxGeoWAM uses the depth in this stage: its Geometry DiT denoises the head-camera XYZ targets.
Both stages use a learning rate of $10^{-5}$ and a global batch size of 128.
During training with the LingBot-VA backbone, we sample the causal attention window $W$ from 4 to 64. It bounds the distance between query and key phase indices: chunk $i$ has video phase $2i$ and action phase $2i+1$.

At deployment, we remove the auxiliary geometry branch and run AuxGeoWAM using LingBot-VA's original inference procedure.
The policy takes the three RGB views, the current language instruction, and the robot state as input; no depth images or XYZ point maps are required.

\subsection{Evaluation and Robustness Protocols}

Unlike the single-instruction training episodes, each evaluation trial consists of two sequential right-arm instructions for the same product: pickup and placement (\cref{tab:supp_real_world_instructions}).
The operator issues the placement instruction only after a successful pickup; a failed grasp cannot be retried within the trial.

In the Clean setup, the tabletop is 74\,cm above the floor and the robot is positioned 50\,cm from the table. Before each trial, we reset the waist pitch to $30^\circ$, waist lift to 0.25\,m, head yaw to $0^\circ$, and head pitch to $25^\circ$, and command both grippers to open (target value 0). We randomize the initial object positions and orientations using the same procedure for all three policies. For example, the juice bottle may start upright or on its side.

\paragraph*{Scoring and success criteria.}
A human evaluator scores each trial from 0 to 3. The robot earns one point for approaching or attempting to grasp the instructed product, one additional point for grasping and lifting it, and a final point for placing it in the felt bag. Points are awarded in order and only for the correct product. The first point requires neither contact nor a successful grasp.
For each task, \emph{Score} is the mean cumulative score across all trials, including failures. Full-task success rate (\emph{SR}) is the percentage of trials in which the robot picks up the instructed product and places it in the felt bag. \Cref{fig:real_world_results}(c) reports both metrics, with the four tasks weighted equally.

\paragraph*{Tabletop perturbations.}
We evaluate the same policies without retraining under two separate tabletop perturbations (\cref{fig:tabletop_robustness}(a)). In the height test, we lower the tabletop from 74 to 68\,cm. In the texture test, we keep it at 74\,cm and randomize the surface across trials.
For each policy, we conduct 20 trials per product in each condition, for a total of 80 trials per condition. In the texture test, the 20 trials for each product are distributed across all five textures.
Both tests use the same full-task success criterion as Clean. \Cref{fig:tabletop_robustness}(b) reports per-product success rates and an overall rate pooled over the 80 trials.